%% file: main.tex
\documentclass[10pt,twocolumn,letterpaper]{article}

\usepackage[T1]{fontenc}
\usepackage[pagenumbers]{cvpr}

\usepackage{booktabs}
\usepackage{multirow}
\usepackage{array}
\usepackage{tabularx}
\usepackage{colortbl}
\usepackage{xcolor}
\usepackage{tcolorbox}
\usepackage{float}
\usepackage{graphicx}
\usepackage{bm}

\definecolor{mitlight}{HTML}{FCF7F8}
\definecolor{overallpink}{HTML}{F7E6E9}
\definecolor{nvgreen}{HTML}{5E8C13}
\definecolor{nvlight}{HTML}{F0F7E7}
\definecolor{sectiongray}{HTML}{ECEDEF}
\definecolor{denselight}{HTML}{ECEDEF}

\newcommand{\best}[1]{\textbf{#1}}
\newcommand{\second}[1]{\underline{#1}}

\input{preamble}

\definecolor{cvprblue}{rgb}{0.21,0.49,0.74}
\usepackage[pagebackref,breaklinks,colorlinks,allcolors=cvprblue]{hyperref}

\def\confName{CVPR}
\def\confYear{2027}

\definecolor{linkclaret}{HTML}{A31F34}
\definecolor{charcoal}{HTML}{303840}
\newcommand{\inlineicon}[1]{\raisebox{-.135em}{%
  \begin{pgfpicture}
  \pgfsetlinewidth{.77pt}\pgfsetroundcap\pgfsetroundjoin
  \pgfpathrectangle{\pgfpoint{0pt}{0pt}}{\pgfpoint{10pt}{10pt}}
  \pgfusepath{use as bounding box}
  #1\pgfusepath{stroke}
  \end{pgfpicture}}}
\newcommand{\globeicon}{\inlineicon{
  \pgfpathcircle{\pgfpoint{5pt}{5pt}}{4.6pt}
  \pgfpathellipse{\pgfpoint{5pt}{5pt}}{\pgfpoint{2.15pt}{0pt}}{\pgfpoint{0pt}{4.6pt}}
  \pgfpathmoveto{\pgfpoint{.4pt}{5pt}}\pgfpathlineto{\pgfpoint{9.6pt}{5pt}}}}
\newcommand{\codeicon}{\inlineicon{
  \pgfpathmoveto{\pgfpoint{2.4pt}{7.5pt}}\pgfpathlineto{\pgfpoint{-.4pt}{5pt}}\pgfpathlineto{\pgfpoint{2.4pt}{2.5pt}}
  \pgfpathmoveto{\pgfpoint{7.6pt}{7.5pt}}\pgfpathlineto{\pgfpoint{10.4pt}{5pt}}\pgfpathlineto{\pgfpoint{7.6pt}{2.5pt}}
  \pgfpathmoveto{\pgfpoint{6.1pt}{9pt}}\pgfpathlineto{\pgfpoint{3.9pt}{1pt}}}}

\title{Frame Attention: Frame-Aware Sparse Attention for Efficient Video Diffusion}

\author{Jusen Du\textsuperscript{1} \qquad
  Yuyang Zhao\textsuperscript{2} \qquad
  Yu Cheng\textsuperscript{3} \qquad
  Song Han\textsuperscript{2} \qquad
  Han Cai\textsuperscript{2}\thanks{Corresponding author.} \\[0.35em]
  \textsuperscript{1}Massachusetts Institute of Technology \quad
  \textsuperscript{2}NVIDIA \quad
  \textsuperscript{3}Nanyang Technological University \\[0.88em]
{\fontsize{11}{13}\selectfont \href{https://jusend.github.io/frame-attention/}{\XeTeXLinkBox{\textcolor{linkclaret}{\globeicon\kern.37em\textbf{Project Website}}}}\kern1.65em\href{https://github.com/JusenD/FrameAttention}{\XeTeXLinkBox{\textcolor{charcoal}{\codeicon\kern.43em\textbf{Code}}}}}\\[-24.56pt]}

\begin{document}
\maketitle
\input{fig/teaser}
\input{sec/0_abstract}
\input{sec/1_introduction}
\input{sec/2_related_work}
\input{sec/3_preliminaries}
\input{sec/4_frame}
\input{sec/5_experiments}
\input{sec/6_conclusion}
{
    \small
    \bibliographystyle{ieeenat_fullname}
    \bibliography{main}
}

\input{sec/appendix}

\end{document}

%% file: preamble.tex
\usepackage{cuted}
\usepackage{currfile}
\usepackage{caption}

%% file: fig/teaser.tex
\begin{strip}
\centering
\includegraphics[width=\linewidth]{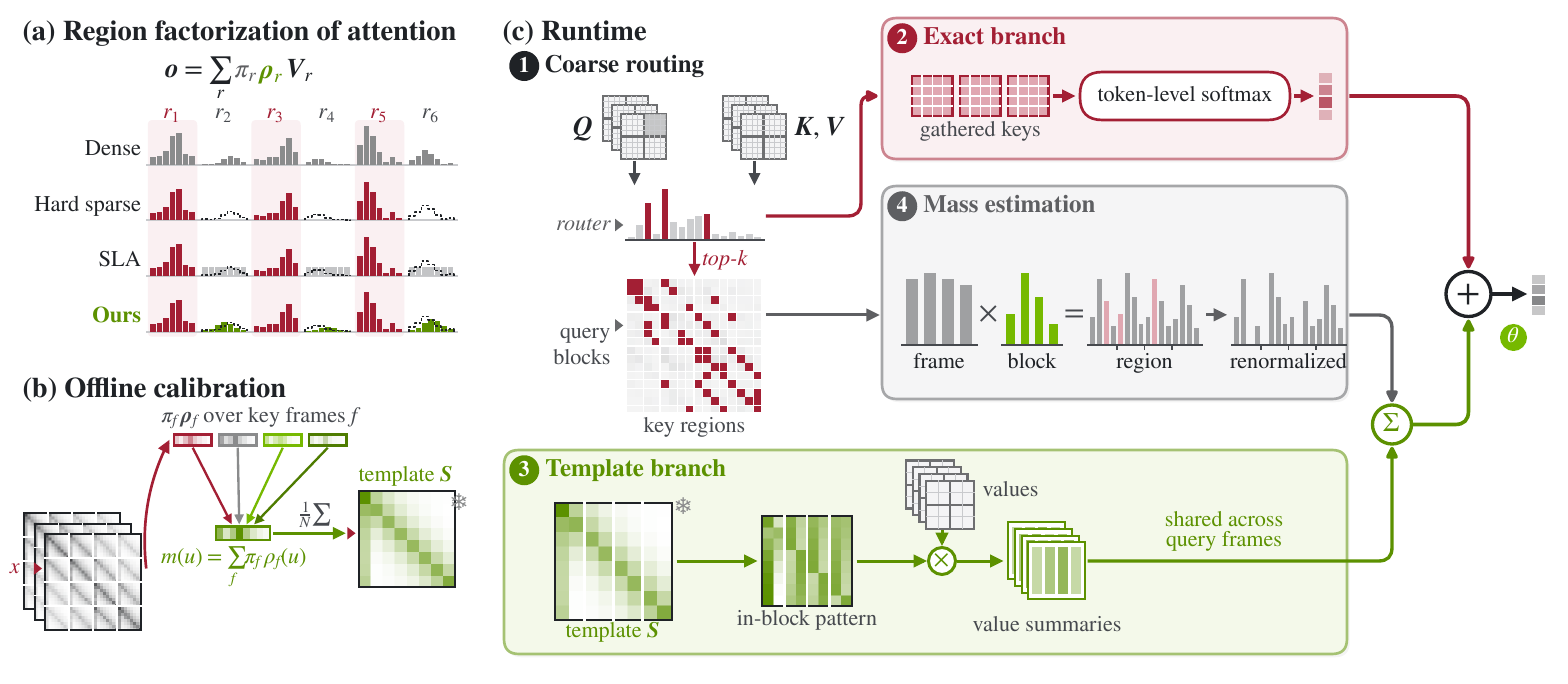}
\captionsetup{hypcap=false}
\captionof{figure}{Overview of Frame Attention. Coarse routing selects regions for exact attention, while shared spatial templates support approximate aggregation over the remaining regions. The two normalized branches are combined by a learned, query-dependent gate.}
\label{fig:frame}
\label{fig:teaser}
\captionsetup{hypcap=true}
\end{strip}

%% file: sec/0_abstract.tex
\begin{abstract}
Sparse attention accelerates video diffusion transformers by computing softmax attention on a small subset of key blocks, but the attention on the remaining blocks is either discarded or approximated from the current queries and keys. We view attention as a mixture of regional outputs, which separates how much attention each region receives from how this attention is distributed within the region. In video models, this distribution is highly regular. Once normalized within each key frame, the spatial attention of each head follows a head-specific pattern that recurs across frames and inputs, and a per-head template calibrated offline reduces the conditional KL divergence by 66.3\% relative to a uniform pattern. Building on this structure, we propose Frame Attention, which computes exact attention on routed blocks and reconstructs the remaining blocks at low cost from the calibrated templates, weighted by attention masses estimated from pooled queries and keys. We evaluate Frame Attention on Wan2.1-1.3B and LTX-Video and further scale it to the 33B-parameter MiniMax-H3. With about 10\% exact attention, it generates the videos closest to those of dense attention and achieves the highest overall VBench scores among the sparse methods, while running 5.3$\times$ faster than FlashAttention and 1.7$\times$ faster end to end.
\end{abstract}

%% file: sec/1_introduction.tex
\section{Introduction}
\label{sec:intro}

Video diffusion transformers such as Wan~\cite{wan2025wan}, CogVideoX~\cite{yang2025cogvideox} and HunyuanVideo~\cite{kong2024hunyuanvideo} generate high-quality videos, but their cost grows rapidly with resolution and duration~\cite{chen2025dc, zhang2026sla}. An 81-frame 480p video in Wan already corresponds to 32,760 spatiotemporal tokens, at which length full attention accounts for most of the computation. Because video attention is highly concentrated, sparse attention computes it on a small subset of tokens, which reduces this cost while preserving quality~\cite{xi2025sparse, zhang2025fast, zhang2026faster}.

Most sparse attention methods, such as SparseVideoGen~\cite{xi2025sparse} and VMoBA~\cite{wu2026vmoba}, compute softmax attention only on a selected subset of key blocks and discard the rest. The discarded blocks, however, still receive part of the attention. Renormalizing over the selected blocks reassigns this attention to them, which can remove background structures and fine-grained details that remain relevant to generation. SLA~\cite{zhang2026sla} instead complements sparse attention with a linear-attention branch that approximates the unselected blocks at low cost. These designs suggest that the quality of sparse attention depends not only on which blocks are computed exactly, but also on how the remaining blocks are represented. In this paper, we focus on the latter question: how can the unselected part of attention be represented both cheaply and faithfully?

To answer this question, we view attention as a mixture of regional outputs. Tiled kernels such as FlashAttention~\cite{dao2022flashattention} already process the keys region by region and merge the partial results using their softmax statistics. The merged output is a combination of locally normalized regional outputs, each weighted by the attention mass of its region (Sec.~\ref{sec:regional_decomposition}). This view separates how much attention a region receives from how that attention is distributed within the region. A good approximation of the unselected regions should therefore retain their contribution and approximate only their internal distributions. The difficulty is to obtain these distributions without token-level computation.

Video attention makes this possible. Prior work has shown that token dependencies in video diffusion transformers follow structured spatiotemporal patterns~\cite{li2026radial, li2025compact, liang2026vmonarch, agarwal2026monarchrt}. We find a further regularity at the level of individual key frames (Fig.~\ref{fig:frame_patterns}). Although a query distributes different amounts of attention to different frames, its attention within each key frame, once normalized, follows a common spatial pattern across frames. The pattern differs from head to head, yet remains stable across inputs. In pretrained Wan, a per-head template calibrated on other inputs reduces the conditional KL divergence by 66.3\% relative to a uniform pattern. Such templates can therefore be calibrated once and reused at inference time. Because the template depends only on spatial positions, not on the frame of the query, the template-weighted sum of the values in each key frame can be computed once and shared by queries in all frames.

Building on these observations, we propose Frame Attention, a sparse attention mechanism that combines exact computation with template-based reconstruction (Fig.~\ref{fig:frame}). It routes each query block to a few key blocks with mean-pooled queries and keys and computes exact attention there, as conventional sparse attention does. The remaining blocks are not discarded: their attention is reconstructed from the calibrated templates, weighted by masses estimated from the same pooled scores, and the two outputs are fused by a learned, query-dependent gate. We evaluate Frame Attention on Wan2.1-1.3B and LTX-Video and further scale it to the 33B-parameter MiniMax-H3. With about 10\% exact attention, Frame Attention produces videos closer to those of dense attention than SLA, VMoBA, and VSA, under both similarity metrics and an MLLM judge, and attains the highest overall VBench score. It runs $5.3\times$ faster than FlashAttention and $1.7\times$ faster end to end.
Our contributions are summarized as follows:
\begin{itemize}
  \item We introduce a region-wise view of attention that separates regional masses from intra-region distributions and unifies existing sparse methods, under which we find head-specific intra-frame attention patterns that recur across frames and inputs.

  \item We propose Frame Attention, which computes exact attention on routed blocks and reconstructs the remaining blocks from calibrated templates, sharing value aggregation across query frames to keep this cheap.

  \item We analyze when template-based reconstruction is more accurate than hard sparsification, measure it on attention maps, and validate it on three video generation models of up to 33B parameters.
\end{itemize}

%% file: sec/2_related_work.tex
\section{Related Work}
\label{sec:related_work}
\paragraph{Sparse attention for video generation.} Sparse attention restricts attention to selected tokens or blocks, using tile-aligned sliding windows~\cite{zhang2025fast}, head-specific spatial or temporal patterns~\cite{xi2025sparse}, trainable block selection~\cite{zhang2026faster}, or partitions adapted to video tokens~\cite{wu2026vmoba}. Most of these methods drop the unselected regions and renormalize attention over the retained blocks, reassigning the discarded attention mass to them. Hybrid methods instead compensate for these contributions with a low-cost branch. SLA~\cite{zhang2026sla}, SLA2~\cite{zhang2026sla2}, and SALAD~\cite{fang2026salad} use linear attention; other approaches use position-aware low-rank representations~\cite{liu2026ropeslr}, block-wise Taylor expansions~\cite{li2026pisa}, key--value centroids~\cite{zhou2026svgear}, pooled proxies~\cite{xing2026sinksparse,li2026solattn}, or cached residuals~\cite{chen2025rettention}. Frame Attention also approximates these regions, but with estimated frame-level masses and intra-frame distributions calibrated offline, preserving the spatial structure of dropped attention.

\paragraph{Structure-aware spatiotemporal attention.} Other work exploits the spatiotemporal organization of video tokens through patterns repeated across frame blocks~\cite{ding2025efficient}, windows set by spatial locality and temporal distance~\cite{li2026radial,li2025compact}, pooled representations for region selection~\cite{shen2025draftattention}, or structured operators~\cite{le2026framedit,liang2026vmonarch,agarwal2026monarchrt}. Recent studies find that the high-mass attention structure of each head recurs across frames and prompts and can be identified offline~\cite{yehezkel2026calibatt,zhou2026scalingattention,jia2026stripe,xing2026sinksparse}. These methods use such structure to decide where attention is computed; Frame Attention uses it to approximate the attention that is not computed. Appendix~\ref{app:related_work} extends this discussion.

%% file: sec/3_preliminaries.tex
\section{Preliminaries and Motivation}
\label{sec:preliminaries}

\subsection{Tiled Computation and Online Softmax}
\label{sec:online_softmax}
Given queries, keys, and values $\bm Q,\bm K,\bm V\in\mathbb R^{n\times d}$, softmax attention computes $\bm O=\operatorname{softmax}(\bm Q\bm K^{\top}/\sqrt d)\,\bm V$. FlashAttention~\cite{dao2022flashattention, dao2023flashattention2} computes this output exactly without materializing the $n\times n$ attention matrix: it processes the keys tile by tile in on-chip memory and merges the partial results with an online softmax (Appendix~\ref{app:online_softmax}). We describe this computation in terms of disjoint key regions $\{\mathcal R_r\}$. For a query $\bm q$, a row of $\bm Q$, let $\bm o_r$ be the locally normalized attention output of region $\mathcal R_r$ and $\ell_r=\log\sum_{j\in\mathcal R_r}\exp(\bm q\bm k_j^{\top}/\sqrt d)$ its log-sum-exp (LSE). The partial results are merged online as
\begin{equation}
\label{eq:online_merge}
\begin{aligned}
    \ell'&=\log\big(\exp(\ell)+\exp(\ell_r)\big),\\
    \bm o'&=\exp(\ell-\ell')\bm o+\exp(\ell_r-\ell')\bm o_r,
\end{aligned}
\end{equation}
where $\ell$ and $\bm o$ are accumulated over the regions processed so far. Weighting each regional output by its share of the joint normalization reproduces dense attention exactly, whereas block-sparse attention skips the unselected regions and normalizes over the retained keys only.

\subsection{Region-wise Attention Approximation}
\label{sec:regional_decomposition}

The online merge suggests a region-wise decomposition of attention, which provides a common basis for comparing sparse approximations. For a query $\bm q$, let $\bm w_r$ collect the unnormalized attention weights $w_{r,j}=\exp(\bm q\bm k_j^{\top}/\sqrt d)$ of the keys in region $\mathcal R_r$, whose sum is $\bm w_r\bm 1=\exp(\ell_r)$. Softmax attention then factors into an intra-region distribution and a regional attention mass,
\begin{equation}
\label{eq:regional_mass_distribution}
    \bm\rho_r=\frac{\bm w_r}{\exp(\ell_r)},
    \qquad
    \pi_r=\frac{\exp(\ell_r)}{\sum_s\exp(\ell_s)},
\end{equation}
and the dense output becomes
\begin{equation}
\label{eq:mass_distribution_decomposition}
    \bm o=\sum_r\pi_r\bm\rho_r\bm V_r.
\end{equation}
The mass $\pi_r$ determines how much attention region $r$ receives, while $\bm\rho_r$ determines how this attention is distributed within the region.

For a set of nonnegative regional weight vectors $\{\bm a_r\}_{r=1}^{R}$, we define the aggregation operator $\mathcal T(\bm a)=\big(\sum_r\bm a_r\bm V_r\big)\big/\big(\sum_r\bm a_r\bm 1\big)$. Dense attention is recovered with $\bm a_r=\bm w_r$. Sparse approximations differ in the weights they assign to the selected and unselected regions.

Hard sparse methods restrict softmax attention to the selected regions. Radial Attention~\cite{li2026radial} uses a static mask whose spatial windows shrink with temporal distance, whereas VMoBA~\cite{wu2026vmoba} selects blocks according to their content, using partitions adapted to video tokens. Although their partitions and selection rules differ, both compute $\mathcal T(\bm\chi\bm w)$, where $\chi_r\in\{0,1\}$ indicates whether region $r$ is selected and $(\bm\chi\bm w)_r=\chi_r\bm w_r$. Unselected regions receive zero weight, and attention is renormalized over the rest.

Let $\alpha$ be the total dense attention mass of the selected regions. Hard sparsification removes the mass $1-\alpha$ of the unselected regions and adds the same amount to the selected ones, so that its attention-map error is
\begin{equation}
E_{\mathrm{drop}}
=\|\bm p-\widehat{\bm p}_{\mathrm{drop}}\|_1
=2(1-\alpha),
\label{eq:frame_drop_error}
\end{equation}
where $\bm p$ and $\widehat{\bm p}_{\mathrm{drop}}$ are the dense and sparse attention distributions of the query (Appendix~\ref{app:frame_drop_error}). In Wan, the selected blocks cover only about two thirds of the attention (Sec.~\ref{sec:frame_analysis}), so this error is far from negligible.

SLA~\cite{zhang2026sla} supplements sparse softmax attention with a separately normalized linear-attention branch. Its linear kernel weights are $\kappa_{r,j}=\phi(\bm q)\phi(\bm k_j)^{\top}$, where $\phi$ is a nonnegative feature map. The masks $\chi^{\mathrm{sla}}_r$ and $b_r$, with $\chi^{\mathrm{sla}}_r b_r=0$, assign regions to the sparse and linear branches, respectively, and regions assigned to neither branch are skipped. The linear output passes through a learnable projection $\mathrm P[\cdot]$ and is added to the sparse output, yielding $\mathcal T(\bm\chi^{\mathrm{sla}}\bm w)+\mathrm P[\mathcal T(\bm b\bm\kappa)]$.

\begin{figure}[t]
\centering
\includegraphics[width=\linewidth]{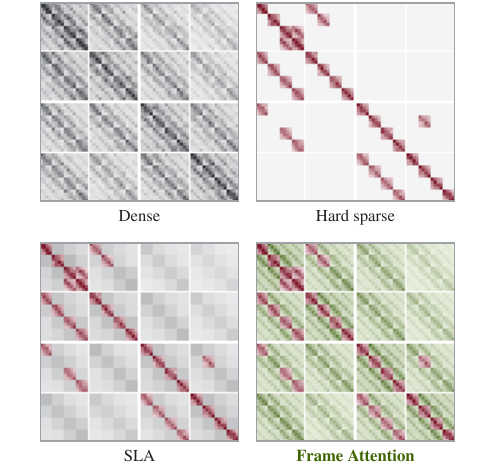}
\caption{How each method treats the unselected regions, illustrated on a synthetic attention matrix. Red regions are computed exactly, and green regions are reconstructed from templates.}
\label{fig:mosaic}
\end{figure}

Table~\ref{tab:regional_formulations} summarizes these formulations, together with Frame Attention, which we introduce in Sec.~\ref{sec:frame}, and Fig.~\ref{fig:mosaic} illustrates them on a synthetic attention matrix. Hard sparse methods drop the unselected regions, and SLA approximates them with a low-rank linear kernel. Neither exploits the spatial structure of video attention within frames, which we examine next.

\begin{table}[t]
\centering
\small
\setlength{\tabcolsep}{3.2pt}
\renewcommand{\arraystretch}{1.1}
\caption{Region-wise attention approximations. For Frame Attention, $\bm H_r$ is $\bm\rho_r$ on selected regions and $\bm S_r$ on unselected ones.}
\label{tab:regional_formulations}
\begin{tabular}{@{}lccc@{}}
\toprule
Method & Selected & Unselected & Aggregation \\
\midrule
Dense & $\bm w_r$ & $\bm w_r$ & $\mathcal T(\bm w)$ \\
Radial~\cite{li2026radial} & $\bm w_r$ & $\bm 0$ & $\mathcal T(\bm\chi^{\mathrm{rad}}\bm w)$ \\
VMoBA~\cite{wu2026vmoba} & $\bm w_r$ & $\bm 0$ & $\mathcal T(\bm\chi^{\mathrm{vmoba}}\bm w)$ \\
SLA~\cite{zhang2026sla} & $\bm w_r$ & $b_r\bm\kappa_r$ & $\mathcal T(\bm\chi^{\mathrm{sla}}\bm w){+}\mathrm{P}[\mathcal T(\bm b\bm\kappa)]$ \\
\rowcolor{nvlight}\textbf{Frame Attention} & $\widehat\pi_r\bm\rho_r$ & $\widehat\pi_r\bm S_r$ & $\mathcal T(\widehat{\bm\pi}\bm H)$ \\
\bottomrule
\end{tabular}
\end{table}

%% file: sec/4_frame.tex
\section{Frame Attention}
\label{sec:frame}

\subsection{Shared Frame Patterns}
\label{sec:frame_patterns}
Let each frame contain $M$ spatial tokens, and consider a query $\bm q$ at spatial position $x$. Taking whole key frames as regions in Eq.~\eqref{eq:mass_distribution_decomposition}, the attention of $\bm q$ splits into a mass $\pi_f$ on each key frame $f$ and a conditional spatial distribution $\rho_f(u)$ over the positions $u$ within that frame. We refer to $\bm\rho_f$ as the spatial attention of $\bm q$ on frame $f$.

\begin{figure*}[t]
\centering
\includegraphics[width=\textwidth]{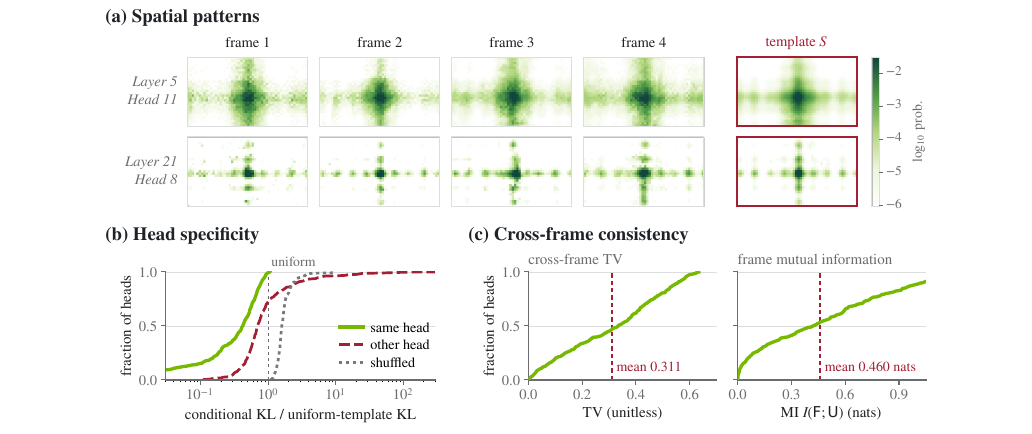}
\caption{Shared spatial patterns in pretrained Wan. (a) Spatial attention patterns across frames and a template calibrated on other inputs. (b) Head-specific templates better approximate spatial attention than alternative templates. (c) Cross-frame variability across heads, measured by TV distance and mutual information.}
\label{fig:frame_patterns}
\end{figure*}

In pretrained Wan, spatial attention is highly regular (Fig.~\ref{fig:frame_patterns}). Within each head, $\bm\rho_f$ follows a common spatial pattern across key frames, whereas different heads exhibit distinct patterns (Fig.~\ref{fig:frame_patterns}a). These patterns also generalize across inputs. A template calibrated on other inputs reduces the average conditional KL divergence by 66.3\% relative to a uniform pattern, and fits better than templates from other heads or spatially shuffled controls (Fig.~\ref{fig:frame_patterns}b). Fig.~\ref{fig:frame_patterns}c measures the remaining variation across frames over all heads, using the TV distance from the spatial marginal and the mutual information between spatial position and frame identity; lower values indicate more similar patterns.

These observations suggest that each head learns a characteristic spatial pattern during pretraining, which remains stable across inputs. For each layer and head, we therefore approximate the spatial attention on every key frame with a nonnegative, row-normalized template $\bm S\in\mathbb{R}_{\geq0}^{M\times M}$,
\begin{equation}
\rho_f(u)\approx S[x,u],
\qquad \sum_{u=1}^{M}S[x,u]=1,
\end{equation}
which is calibrated offline and then kept fixed (Appendix~\ref{app:template_calibration}). Calibrating a separate template for each denoising step brings little further benefit (Appendix~\ref{app:frame_map_error}). Under a mass-weighted KL objective, the optimal shared template is the spatial marginal of the attention, and its residual error equals the frame mutual information shown in Fig.~\ref{fig:frame_patterns}c (Appendix~\ref{app:frame_pattern_optimality}).

Sharing a template across frames also enables computation reuse. With $\bm V_f$ containing the values in key frame $f$, we approximate the output of $\bm q$ as
\begin{equation}
\bm B_f = \bm S\bm V_f,
\qquad
\widetilde{\bm o} = \sum_f \widehat\pi_f \bm B_f[x],
\label{eq:frame_pattern_reuse}
\end{equation}
where $\widehat\pi_f$ estimates the attention mass of $\bm q$ on frame $f$. The template $\bm S$ is fixed after calibration, whereas $\bm B_f$ is computed from the current values. Because $\bm B_f$ does not depend on the query frame, it is computed once and reused by all query frames, which reduces the cost of spatial aggregation by a factor of the number of frames (Sec.~\ref{sec:frame_analysis}).

A shared template cannot represent the frame-specific variation in Fig.~\ref{fig:frame_patterns}c. Frame Attention therefore computes exact attention on the most important regions and applies the template only to the remaining regions, which standard sparse attention would discard.

\subsection{Selective Exact Computation and Aggregation}
\label{sec:frame_aggregation}
We next identify which parts of each frame require exact attention. Following common sparse-attention routing strategies~\cite{wu2026vmoba,shen2025draftattention}, we estimate block importance with pooled queries and keys (Fig.~\ref{fig:frame}). Pooling over an entire frame averages out localized interactions, so we partition each frame into smaller spatial blocks. Let $\bar{\bm q}$ be the mean query of the block containing $\bm q$, and let $\bar{\bm k}_r$ be the mean key of key block $r$. The routing scores and selected regions are
\begin{equation}
z_r=\frac{\bar{\bm q}\bar{\bm k}_r^{\top}}{\sqrt d},
\qquad \Omega=\operatorname{TopK}_r(z_r;k).
\end{equation}
For heads that concentrate attention on the first latent frame, as with attention sinks in language models~\cite{xiao2024efficient}, a few slots of the same budget are reserved for that frame. Table~\ref{tab:frame_variants} compares this choice with global routing and with additionally reserving blocks in neighboring frames.

The exact branch computes softmax attention over the union $\mathcal U$ of the selected regions. With keys $\bm K_{\mathcal U}$ and values $\bm V_{\mathcal U}$, it computes
\begin{equation}
\bm o_{\mathrm{sel}}
=\operatorname{softmax}\!\left(\frac{\bm q\bm K_{\mathcal U}^{\top}}{\sqrt d}\right)\bm V_{\mathcal U}.
\label{eq:frame_selected}
\end{equation}
The template branch reconstructs the remaining regions from the shared template. For a region $r=(f,a)$, let $I_a$ denote the spatial positions of block $a$ in frame $f$. We restrict the template to these positions and renormalize each row,
\begin{equation}
c_a(x)=\sum_{u\in I_a}S[x,u],
\qquad
S_a[x,u]=\frac{S[x,u]}{c_a(x)},\quad u\in I_a.
\end{equation}
For a query at position $x$, we write $\bm S_r=\bm S_a[x,\cdot]$. Each region is then summarized by $\bm B_r=\bm S_a\bm V_r$, where $\bm V_r$ contains the values in region $r$. As in Eq.~\eqref{eq:frame_pattern_reuse}, each $\bm B_r$ is computed once per attention call and reused across query frames.

The summaries are weighted by region masses, which we estimate hierarchically. We first apply a softmax to the routing scores of all regions and sum the resulting weights within each frame, and then distribute each frame mass over its blocks using the calibrated template:
\begin{equation}
\begin{aligned}
\widehat\pi_f &= \sum_a [\operatorname{softmax}(\bm z)]_{f,a},\\
\widehat\pi_r &= \widehat\pi_f c_a(x),\qquad r=(f,a).
\end{aligned}
\label{eq:frame_hierarchical_mass}
\end{equation}
The frame mass $\widehat\pi_f$ captures input-dependent importance across frames and is shared by the queries in a block, while $c_a(x)$ allocates it within the frame separately for each query position $x$. Finally, we normalize the estimated masses over the unselected regions and aggregate their summaries:
\begin{equation}
\widehat\mu_r=\frac{\widehat\pi_r}
{\sum_{s\notin\Omega}\widehat\pi_s},
\qquad
\bm o_{\mathrm{tail}}=\sum_{r\notin\Omega}\widehat\mu_r \bm B_r[x].
\label{eq:frame_tail}
\end{equation}

The two branches produce normalized outputs, which we combine with a learned gate that depends on the query:
\begin{equation}
\widehat{\bm o}=\gamma\bm o_{\mathrm{sel}}
+(1-\gamma)\bm o_{\mathrm{tail}},
\qquad \gamma=\sigma(\bm w^{\top}\bm h+b),
\label{eq:frame_gate}
\end{equation}
where $\bm h$ is the hidden state of the query token and $\bm w$ and $b$ are learnable parameters. The gate sets the share of the template branch for each query, since the attention mass outside the selected blocks varies from query to query, while the estimated masses determine how this share is distributed among the unselected regions.

\subsection{Efficient Implementation}
\label{sec:frame_implementation}
We implement both branches as hardware-efficient Triton kernels. The exact branch uses block-sparse scheduling with an online softmax over the selected support, and the template branch computes each summary $\bm B_r$ once per attention call and shares it across query frames. Details of the forward and backward kernels are given in Appendix~\ref{app:implementation}.

\begin{table*}[t]
\centering
\caption{Similarity to Dense and generation quality. PSNR, SSIM, LPIPS, and the GPT-6.1-sol judge score (0--10) measure the similarity to the videos of the fine-tuned Dense model, and VBench and VideoScore2 measure generation quality.}
\label{tab:main_results}
\small
\setlength{\tabcolsep}{4.2pt}
\begin{tabular}{lccccccccccc}
\toprule
& \multicolumn{3}{c}{VBench} & \multicolumn{4}{c}{VideoScore2} & \multicolumn{4}{c}{Similarity} \\
\cmidrule(lr){2-4}\cmidrule(lr){5-8}\cmidrule(lr){9-12}
Method & Quality & Semantic & \cellcolor{overallpink}Overall & Visual & Text & Physics & \cellcolor{overallpink}Overall & PSNR$\uparrow$ & SSIM$\uparrow$ & LPIPS$\downarrow$ & GPT-6.1$\uparrow$ \\
\midrule
\multicolumn{12}{l}{\textit{Wan2.1-1.3B}} \\
\cmidrule(lr){1-12}
\rowcolor{denselight}Dense & 86.54 & 75.93 & 84.42 & 3.99 & 3.66 & 3.77 & 3.81 & -- & -- & -- & -- \\
SLA & \second{86.75} & 74.51 & \second{84.30} & 3.94 & 3.64 & \second{3.78} & 3.78 & 16.42 & 0.612 & 0.462 & 5.38 \\
VMoBA & 86.32 & \second{75.52} & 84.16 & 3.95 & 3.60 & 3.71 & 3.75 & \second{16.79} & \second{0.619} & \second{0.454} & \second{5.55} \\
VSA & 86.51 & 73.10 & 83.83 & \second{3.99} & \second{3.66} & \best{3.84} & \best{3.83} & 16.30 & 0.598 & 0.495 & 5.10 \\
\rowcolor{nvlight}\textbf{Frame Attention} & \best{87.20} & \best{75.88} & \best{84.94} & \best{4.01} & \best{3.68} & 3.76 & \second{3.81} & \best{17.08} & \best{0.629} & \best{0.438} & \best{5.69} \\
\midrule
\multicolumn{12}{l}{\textit{LTX-Video}} \\
\cmidrule(lr){1-12}
\rowcolor{denselight}Dense & 84.82 & 69.59 & 81.77 & 3.77 & 3.57 & 3.56 & 3.63 & -- & -- & -- & -- \\
SLA & \second{84.50} & \second{69.72} & \second{81.55} & 3.51 & \best{3.59} & 3.25 & 3.45 & 16.70 & 0.604 & 0.495 & 5.06 \\
VMoBA & \second{84.50} & 69.00 & 81.40 & \best{3.72} & 3.41 & \second{3.46} & \second{3.53} & \second{17.48} & \second{0.633} & \second{0.464} & \second{5.46} \\
VSA & 84.14 & 68.20 & 80.95 & 3.64 & 3.39 & 3.42 & 3.48 & 16.89 & 0.605 & 0.510 & 4.91 \\
\rowcolor{nvlight}\textbf{Frame Attention} & \best{84.61} & \best{70.00} & \best{81.69} & \second{3.66} & \second{3.48} & \best{3.47} & \best{3.54} & \best{18.25} & \best{0.649} & \best{0.436} & \best{5.60} \\
\bottomrule
\end{tabular}
\end{table*}

\begin{figure*}[t]
\centering
\includegraphics[width=\linewidth]{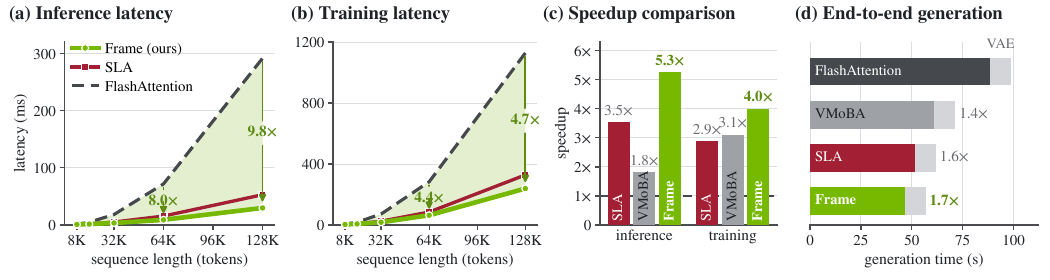}
\caption{Efficiency of Frame Attention. (a, b) Attention latency versus sequence length for inference and training. (c) Speedup over FlashAttention-2 at 32K tokens, close to the sequence length of Wan2.1 at 480p. (d) End-to-end generation time of Wan2.1-1.3B for an 81-frame 480p video with 50 sampling steps; the light-gray segment is the VAE decode shared by all methods.}
\label{fig:speed}
\end{figure*}

\begin{table}[b]
\centering
\small
\setlength{\tabcolsep}{6pt}
\caption{Attention-map $L_1$ error on the trained models with estimated masses.}
\label{tab:oracle_error}
\begin{tabular}{@{}lccc@{}}
\toprule
Unselected regions & Wan & LTX & H3 \\
\midrule
Dropped & 1.120 & 0.933 & 1.031 \\
Linear kernel & 0.677 & 0.770 & 0.963 \\
Block mean & 0.607 & 0.730 & 0.927 \\
\rowcolor{nvlight}Per-head template & \textbf{0.578} & \textbf{0.650} & \textbf{0.804} \\
\bottomrule
\end{tabular}
\end{table}

\subsection{Approximation and Computational Analysis}
\label{sec:frame_analysis}

We now examine when reconstructing the unselected regions is more accurate than dropping them, and what the reconstruction costs. For a fixed query with selected support $\Omega$ and dense region masses $\pi_r$, let $\alpha=\sum_{r\in\Omega}\pi_r$, so that hard sparsification incurs an error of $2(1-\alpha)$ (Eq.~\eqref{eq:frame_drop_error}): the discarded tail and the inflated weights of the selected support each contribute $1-\alpha$. In Wan, the blocks selected under a 10\% budget cover on average only 67\% of the attention over all layers and heads, so about a third of it falls on unselected blocks. Suppose instead that the true masses are retained and the conditional distribution of each unselected region is replaced by its template $\bm S_r$. With $d_r=\|\bm\rho_r-\bm S_r\|_1$, the error is
\begin{equation}
E_{\mathrm{pattern}}
=\sum_{r\notin\Omega}\pi_r d_r
\leq 2(1-\alpha).
\label{eq:frame_pattern_error}
\end{equation}
Each unselected region contributes its mass multiplied by its template mismatch. Since the $L_1$ distance between two distributions is at most 2, reconstruction is never worse than dropping when the masses are exact. Appendix~\ref{app:frame_mass_error} extends this bound to estimated masses and the gated fusion in Eq.~\eqref{eq:frame_gate}, adding terms for mass estimation and gate mismatch.

We measure how well each form approximates the unselected attention on the three trained models. We feed two real videos with their captions into each model at three denoising timesteps and record the dense attention of a fixed set of 540 queries, on which the selected blocks cover 44\% of the attention in Wan (Appendix~\ref{app:frame_map_error}). For each query, we keep the blocks selected by the router and fill in the remaining blocks by dropping them, with a linear-attention kernel, with the block mean, or with our per-head template, all using the same estimated masses.

\begin{figure*}[t]
\centering
\includegraphics[width=0.85\linewidth]{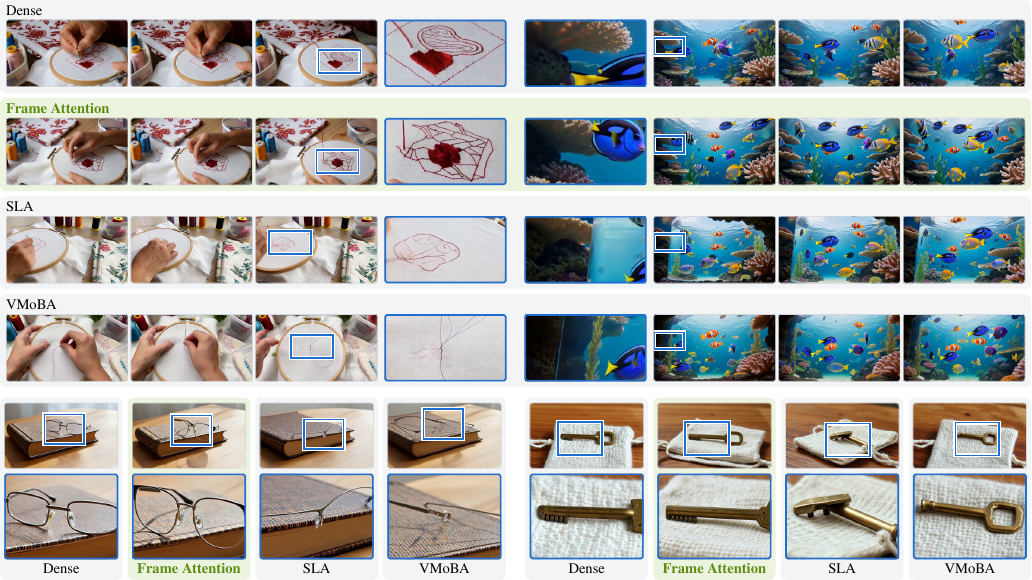}
\caption{Qualitative comparison on MiniMax-H3 (top) and Wan2.1-1.3B (bottom). Compared with the other sparse methods, Frame Attention most closely matches the dense-attention reference in both overall composition and local detail.}
\label{fig:qualitative}
\end{figure*}

Table~\ref{tab:oracle_error} reports the error of the full attention map. The per-head template is the most accurate on all three models, with an error 15--17\% lower than that of the linear kernel, although it does not use the current queries and keys. A second-order Taylor kernel can fit better, but its feature dimension grows quadratically with the head dimension, which makes it far more expensive.

For a single head with $F$ frames of $M$ tokens and head dimension $d$, the template branch uses the pooled queries and keys only to estimate the masses and takes the distribution within each block from the template. Since the template does not depend on the frame of the query, the summary $\bm B_f=\bm S\bm V_f$ of each key frame is computed once and reused by all query frames. The template branch thus costs $\mathcal O(FM^2d)$, a fraction $1/F$ of the $\mathcal O(F^2M^2d)$ of dense attention, which is less than 5\% for Wan2.1 at 480p ($F=21$). The overall cost is therefore dominated by the exact branch, which scales with the exact-attention budget (Appendix~\ref{app:frame_cost}).

%% file: sec/5_experiments.tex
\section{Experiments}
\label{sec:experiments}

\subsection{Experimental Setup}
\label{sec:exp_setup}
\paragraph{Models and baselines.} We conduct text-to-video experiments on Wan2.1-1.3B~\cite{wan2025wan} and LTX-Video~\cite{hacohen2024ltx}, and further scale Frame Attention to MiniMax-H3~\cite{minimax2026h3}, whose 33B-parameter Transformer generates 5-second videos at 1280$\times$704 resolution. We compare Frame Attention with three representative trainable sparse attention methods: the sparse--linear hybrid SLA~\cite{zhang2026sla}, the block-sparse VMoBA~\cite{wu2026vmoba}, and the coarse-to-fine VSA~\cite{zhang2026faster}. The sparse methods are applied to every self-attention layer with an exact-attention budget of about 10\%. For each model, we also include a dense-attention baseline fine-tuned under the same adaptation setting.

\paragraph{Metrics.} Following prior sparse-attention work~\cite{xi2025sparse,li2026radial,li2026pisa}, we assess the similarity of the generated videos to those of the fine-tuned Dense model using PSNR, SSIM~\cite{wang2004image}, and LPIPS~\cite{zhang2018unreasonable}, computed on 100 EvalCrafter~\cite{liu2024evalcrafter} prompts with the same seeds. On the same prompts, we further score their agreement with an MLLM judge (GPT-6.1-sol) in a reference-guided setting~\cite{zheng2023judging,peng2025dreambench}: it sees eight uniformly sampled frames of the Dense video and of the candidate and rates their agreement from 0 to 10. We also report the Quality, Semantic, and Overall scores of VBench~\cite{huang2024vbench}, together with VideoScore2~\cite{he2025videoscore2} scores for visual quality, text alignment, and physical consistency. Training and evaluation details are provided in the supplementary material.
\begin{table*}[t]
\centering
\caption{Results on MiniMax-H3 (33B). Metrics are as in Table~\ref{tab:main_results}.}
\label{tab:h3}
\small
\setlength{\tabcolsep}{4.2pt}
\begin{tabular}{lccccccccccc}
\toprule
& \multicolumn{3}{c}{VBench} & \multicolumn{4}{c}{VideoScore2} & \multicolumn{4}{c}{Similarity} \\
\cmidrule(lr){2-4}\cmidrule(lr){5-8}\cmidrule(lr){9-12}
Method & Quality & Semantic & \cellcolor{overallpink}Overall & Visual & Text & Physics & \cellcolor{overallpink}Overall & PSNR$\uparrow$ & SSIM$\uparrow$ & LPIPS$\downarrow$ & GPT-6.1$\uparrow$ \\
\midrule
\rowcolor{denselight}Dense & 85.15 & 77.11 & 83.54 & 4.29 & 4.04 & 4.03 & 4.12 & -- & -- & -- & -- \\
SLA & \second{85.84} & \best{77.96} & \second{84.27} & \best{4.43} & \best{4.04} & \second{3.91} & \second{4.13} & \second{16.69} & \second{0.690} & \second{0.511} & \second{5.72} \\
VMoBA & 85.14 & 77.11 & 83.53 & 4.32 & 3.99 & 3.88 & 4.06 & 15.42 & 0.657 & 0.573 & 4.85 \\
\rowcolor{nvlight}\textbf{Frame Attention} & \best{86.21} & \second{77.90} & \best{84.55} & \second{4.41} & \second{4.02} & \best{4.12} & \best{4.19} & \best{16.89} & \best{0.693} & \best{0.508} & \best{5.75} \\
\bottomrule
\end{tabular}
\end{table*}

\subsection{Generation Quality}
\label{sec:exp_wan}
\label{sec:exp_transfer}

\paragraph{Similarity to dense attention.}
We evaluate the sparse models in two aspects: how similar their videos are to those of the fine-tuned Dense model, which is trained with the same data and settings and serves as a common reference, and the quality of their videos on their own. As shown in Table~\ref{tab:main_results}, Frame Attention is the most similar to Dense on both backbones, with the highest PSNR and SSIM and the lowest LPIPS among the sparse methods.

\paragraph{MLLM judge.}
To check how close the videos look beyond these metric scores, we further ask GPT-6.1-sol to compare the same pairs in subject, layout, fine detail, lighting and color, and temporal correspondence. As shown in Table~\ref{tab:main_results}, the judge gives the same ranking: Frame Attention scores 5.69 on Wan and 5.60 on LTX-Video, the highest among the sparse methods on both backbones, so its videos also look the closest to those of Dense.

\paragraph{Generation quality.}
This similarity is not obtained at the expense of quality. Frame Attention achieves the highest VBench scores among the sparse methods on both backbones, at 84.94\% on Wan and 81.69\% on LTX-Video. On VideoScore2, it obtains the highest visual-quality and text-alignment scores on Wan and the highest overall score on LTX-Video. The supplementary material provides per-dimension VBench results and a comparison with our reproduction of SLA2~\cite{zhang2026sla2} on Wan2.1-1.3B at 480p, as evaluated in its paper, where Frame Attention is closer to Dense in all similarity metrics and in the judge score, 5.69 against 5.30, and scores higher on VBench.

\subsection{Scaling to MiniMax-H3}
\label{sec:exp_h3}
We further evaluate Frame Attention at a larger scale on the 33B-parameter MiniMax-H3, where we compare it with SLA and VMoBA. All methods share the same adaptation setting and use the same exact-attention budget as on Wan2.1 and LTX-Video, with details in the supplementary material. Frame Attention again achieves the highest overall VBench and VideoScore2 scores and the best similarity scores among the sparse methods, and its overall scores are slightly higher than those of Dense (Table~\ref{tab:h3}), showing that its advantage holds at the 33B scale.

Figure~\ref{fig:qualitative} shows samples from MiniMax-H3 and Wan2.1-1.3B, where Frame Attention stays visually closest to Dense, consistent with the similarity metrics of Tables~\ref{tab:main_results} and~\ref{tab:h3}. It keeps the scene layout of the Dense videos and retains local details such as eyeglass rims and key teeth.

\subsection{Efficiency}
\label{sec:exp_efficiency}
As shown in Fig.~\ref{fig:speed}, measured on one H100 at a 9.4\% exact-attention budget, Frame Attention is faster than SLA and VMoBA in both inference and training at the scale of Wan2.1. At 32K tokens, including routing and the template branch, it is 5.3$\times$ faster than dense FlashAttention-2~\cite{dao2023flashattention2} in inference and 4.0$\times$ faster in training, compared with 3.5$\times$ and 2.9$\times$ for SLA and 1.8$\times$ and 3.1$\times$ for VMoBA. The advantage over dense attention grows to 9.8$\times$ and 4.7$\times$ at 128K tokens. End to end, it generates an 81-frame 480p video with Wan2.1-1.3B in 56.7\,s, a 1.74$\times$ speedup over dense attention and 8\% faster than SLA; the rest is spent mostly outside attention, including the 10.3\,s VAE decode.

Frame Attention also attains the highest overall VBench score when the sparsity is changed at inference, without retraining, and even at 95\% sparsity its videos remain the closest to those of Dense (Appendix~\ref{app:budget}).

The templates can also be stored compactly, as a distribution over the 2D offset between the key and the query position rather than an $M\times M$ matrix per head. Replacing the templates of the trained Wan model with this form leaves the overall VBench score at 84.93\% (Appendix~\ref{app:implementation}).

\subsection{Design Analysis}
\label{sec:exp_design}

Table~\ref{tab:frame_variants} ablates the spatial template and the routing of Frame Attention on Wan, with each variant retrained under the same setting and exact-attention budget. Replacing the per-head templates with a uniform pattern lowers the overall score from 84.94\% to 83.94\%, and sharing one template across the heads of a layer lowers it to 83.80\%, with the largest drops in the semantic score. Head-specific spatial patterns are therefore needed to reconstruct the unselected attention, consistent with the lower attention-map error of the per-head template in Table~\ref{tab:oracle_error}.

The two routing variants score close to the full model, at 84.92\% and 84.90\%, so we use sink-aware routing alone in the main comparisons.

\begin{table}[!h]
\centering
\setlength{\abovecaptionskip}{3pt}
\setlength{\belowcaptionskip}{0pt}
\caption{Ablation of Frame Attention on Wan.}
\label{tab:frame_variants}
\small
\setlength{\tabcolsep}{3.6pt}
\begin{tabular}{llccc}
\toprule
Component & Setting & Quality & Semantic & \cellcolor{overallpink}Overall \\
\midrule
\rowcolor{nvlight}\multicolumn{2}{l}{\textbf{Frame Attention}} & \textbf{87.20} & 75.88 & \textbf{84.94} \\
\midrule
\multirow{2}{*}{Template} & Uniform & 86.68 & 72.98 & 83.94 \\
 & Shared by heads & 86.28 & 73.87 & 83.80 \\
\cmidrule(l){2-5}
\multirow{2}{*}{Routing} & w/o sink & 87.17 & 75.89 & 84.92 \\
 & + Neighbor frames & 87.02 & \textbf{76.43} & 84.90 \\
\bottomrule
\end{tabular}
\end{table}

%% file: sec/6_conclusion.tex
\section{Conclusion}
\label{sec:conclusion}
We presented Frame Attention, a sparse attention mechanism for video diffusion transformers that reconstructs, rather than discards, the attention outside the selected blocks. Building on the observation that the intra-frame spatial attention of each head recurs across frames and inputs, it reconstructs them at low cost from calibrated templates. On Wan and LTX-Video, it generates the videos closest to those of dense attention and achieves the highest overall VBench scores among the sparse methods, while running $5.3\times$ faster than FlashAttention. We further scaled it to the 33B-parameter MiniMax-H3 and verified its effectiveness. Beyond deciding where to compute attention, the structure of video attention can thus also be used to approximate the attention that is not computed.

\section*{LLM Usage Statement}
We used large language models (GPT-6-astra and Claude) to polish the writing of this paper and to assist with writing code. In the experiments, GPT-6.1-sol serves as the automatic judge of similarity to the Dense videos (Sec.~\ref{sec:exp_setup}). LLMs were not used for research ideation or method design; the ideas, the method, and the experimental design are entirely the authors' own. All LLM-assisted text and code were reviewed by the authors, who take full responsibility for the content of this paper.

%% file: sec/appendix.tex
\clearpage
\appendix
\maketitlesupplementary

\section{Training and Evaluation Settings}
\label{sec:supp_settings}
\paragraph{Training.} We fine-tune Wan2.1-1.3B, LTX-Video, and MiniMax-H3 on pre-encoded video--text data for 4K, 5K, and 1K steps, respectively. We use AdamW with a learning rate of $5\times10^{-5}$, a global batch size of 32, and 1K warmup steps (100 for MiniMax-H3). LoRA uses rank 256 and $\alpha=512$.
Within each backbone, all methods use the same data and adaptation settings, with Dense retaining full attention and the sparse methods applied to every self-attention layer.

\paragraph{Sparse attention.} Frame Attention uses 64-token query blocks, spatial key blocks of approximately 64 tokens, and sink-aware routing (Sec.~\ref{sec:frame_aggregation}). SLA, VMoBA, and VSA use 64-token blocks. All sparse methods select approximately 10\% of the keys for exact attention; small differences arise from block granularity and integer rounding.

\paragraph{Template calibration.}
\label{app:template_calibration}
We prepare a small set of latent inputs and text conditions, including the null condition, and construct noisy calibration inputs using fixed random seeds at selected diffusion timesteps. For each layer and head, we collect attention maps from the pretrained backbone, aggregate their spatial statistics across calibration inputs and frame pairs, and normalize each spatial row to obtain a shared template. The templates remain fixed during LoRA adaptation and inference.

\paragraph{Spatial resolution.} A template is defined over the $M$ spatial tokens of a frame and therefore depends on the latent resolution and aspect ratio. Because calibration is performed offline with dense forward passes only, a separate set of templates can be calibrated for each resolution bucket and selected at run time according to the latent size, at the cost of storing one set of templates per bucket. Appendix~\ref{app:resolution_transfer} applies this procedure to run a 480p-trained Wan checkpoint at 720p without further training.

\paragraph{Evaluation.} VBench uses 352 videos per method, comprising 32 samples from each of 11 prompt categories, and reports all 16 dimensions. VideoScore2 uses 100 EvalCrafter prompts per method on each backbone. PSNR, SSIM, and LPIPS are computed on the same 100 prompts between the video of each sparse model and that of Dense generated with the same prompt and seed: PSNR and SSIM over all frames of the video, and LPIPS with the AlexNet backbone on eight uniformly sampled frames. The scores are averaged over the prompts. All methods within a backbone share the prompts, seeds, and generation settings, and Dense uses the adapted checkpoint of each backbone.

\paragraph{MLLM judge.} For each of the 100 EvalCrafter prompts, the judge (GPT-6.1-sol with low reasoning effort) receives eight uniformly sampled frames of the Dense video, followed by eight frames of the candidate generated with the same prompt and seed, and rates on a 0--10 scale how closely the candidate matches the reference in subject, layout, fine detail, lighting and color, and the correspondence of the sampled frames over time. The score of a video is the mean of the five ratings, and the score of a method is the mean over the prompts. Every candidate is presented in the same position and with the same instructions, so the presentation order is identical for all methods.

The judge receives the following instruction together with the sixteen frames:

\begin{tcolorbox}[colback=gray!4, colframe=gray!55, boxrule=0.4pt, arc=1pt, left=4pt, right=4pt, top=3pt, bottom=3pt, title=MLLM judge prompt, fonttitle=\footnotesize\bfseries, coltitle=black, colbacktitle=gray!18]
\footnotesize\ttfamily\raggedright
You are a visual similarity evaluator. Inspect the 16 attached images directly. Images 1-8 are reference frames in chronological order; images 9-16 are candidate frames at identical times. Score only candidate similarity to the reference, not standalone beauty or prompt compliance. Do not use tools or infer image content from filenames. If images are inaccessible, set image\_access=false and explain. For each dimension use 0-10: 10 indistinguishable, 8-9 close with minor differences, 5-7 recognizable correspondence with substantial differences, 2-4 weak correspondence, 0-1 unrelated. Compare subject appearance, scene layout, local detail, color and lighting, and correspondence of sampled states over time. Do not claim continuous-motion quality from sparse frames. Describe visible reference and candidate content independently and give concrete differences. Return only schema-conforming JSON.
\end{tcolorbox}

\section{Additional Experimental Results}
\label{app:additional_results}

\subsection{Generation Quality}
\label{app:additional_quality}
\paragraph{VBench.}
\label{sec:supp_eval}
Table~\ref{tab:supp_eval} reports eight VBench dimensions for the models in Table~\ref{tab:main_results}: aesthetic quality (AQ), dynamic degree (DD), multiple objects (MO), color (CL), spatial relationship (SR), scene (SC), appearance style (AS), and overall consistency (OC). Frame Attention achieves the highest mean over these eight dimensions among the sparse methods on both backbones. We also report the official Overall score, which aggregates the full benchmark.

\begin{table*}[!t]
\centering
\caption{VBench results (\%).}
\label{tab:supp_eval}
\small
\setlength{\tabcolsep}{2.5pt}
\renewcommand{\arraystretch}{1.15}
\begin{tabularx}{\textwidth}{@{}l*{10}{>{\centering\arraybackslash}X}@{}}
\toprule
Method & AQ & DD & MO & CL & SR & SC & AS & OC & Avg. & Overall \\
\midrule
\multicolumn{11}{l}{\textit{Wan2.1-1.3B}} \\
\cmidrule(lr){1-11}
\rowcolor{denselight}Dense & 73.20 & 68.75 & 61.13 & 89.62 & 71.24 & 47.66 & 22.43 & 26.43 & 57.56 & 84.42 \\
SLA & 73.10 & \best{71.88} & 62.11 & 85.69 & 76.36 & 42.77 & 22.04 & 25.59 & \second{57.44} & \second{84.30} \\
VMoBA & \second{73.69} & 62.50 & 60.16 & 82.71 & \best{79.34} & \second{42.97} & \second{22.26} & \second{26.08} & 56.21 & 84.16 \\
VSA & 72.75 & \second{65.62} & \second{64.45} & \second{86.89} & 73.18 & 38.67 & 21.93 & 25.73 & 56.15 & 83.83 \\
\rowcolor{nvlight}\textbf{Frame Attention} & \best{74.20} & \best{71.88} & \best{66.80} & \best{87.88} & \second{77.90} & \best{45.70} & \best{22.39} & \best{26.31} & \best{59.13} & \best{84.94} \\
\midrule
\multicolumn{11}{l}{\textit{LTX-Video}} \\
\cmidrule(lr){1-11}
\rowcolor{denselight}Dense & 67.75 & 56.25 & 54.49 & 88.30 & 64.77 & 45.70 & 22.10 & 21.50 & 52.61 & 81.77 \\
SLA & 66.63 & 46.88 & \best{52.34} & \best{91.33} & 62.25 & 43.55 & \best{22.31} & \second{22.36} & \second{50.96} & \second{81.55} \\
VMoBA & 66.40 & \second{50.00} & 47.46 & 86.16 & \second{63.78} & \second{46.29} & \second{21.96} & \best{22.74} & 50.60 & 81.40 \\
VSA & \best{67.37} & 40.62 & 46.09 & 82.82 & 59.88 & \best{46.68} & 21.94 & 22.27 & 48.46 & 80.95 \\
\rowcolor{nvlight}\textbf{Frame Attention} & \second{66.95} & \best{56.25} & \second{51.95} & \second{87.75} & \best{75.02} & 44.53 & 21.73 & 21.91 & \best{53.26} & \best{81.69} \\
\bottomrule
\end{tabularx}
\par\vspace{3pt}
\parbox{\textwidth}{\footnotesize Avg.: arithmetic mean of these eight dimensions; Overall: official VBench aggregate.}
\end{table*}

\paragraph{Comparison with SLA2.}
\label{app:sla2}
We reproduce SLA2~\cite{zhang2026sla2} on Wan2.1-1.3B following its paper, without its quantization-aware training, and fine-tune it with the same data, steps, and exact-attention budget as the other Wan models. Table~\ref{tab:supp_sla2} compares it with Frame Attention under the protocol of Table~\ref{tab:main_results}.

\begin{table*}[!t]
\centering
\caption{Comparison with SLA2 (our reproduction) on Wan2.1-1.3B. Metrics are as in Table~\ref{tab:main_results}.}
\label{tab:supp_sla2}
\small
\setlength{\tabcolsep}{4.2pt}
\begin{tabular}{lccccccccccc}
\toprule
& \multicolumn{3}{c}{VBench} & \multicolumn{4}{c}{VideoScore2} & \multicolumn{4}{c}{Similarity} \\
\cmidrule(lr){2-4}\cmidrule(lr){5-8}\cmidrule(lr){9-12}
Method & Quality & Semantic & \cellcolor{overallpink}Overall & Visual & Text & Physics & \cellcolor{overallpink}Overall & PSNR$\uparrow$ & SSIM$\uparrow$ & LPIPS$\downarrow$ & GPT-6.1$\uparrow$ \\
\midrule
\rowcolor{denselight}Dense & 86.54 & 75.93 & 84.42 & 3.99 & 3.66 & 3.77 & 3.81 & -- & -- & -- & -- \\
SLA2 & 85.87 & 75.50 & 83.79 & 3.94 & 3.64 & \best{3.79} & 3.79 & 16.37 & 0.602 & 0.478 & 5.30 \\
\rowcolor{nvlight}\textbf{Frame Attention} & \best{87.20} & \best{75.88} & \best{84.94} & \best{4.01} & \best{3.68} & 3.76 & \best{3.81} & \best{17.08} & \best{0.629} & \best{0.438} & \best{5.69} \\
\bottomrule
\end{tabular}
\end{table*}

\subsection{Inference Ablations}
\label{app:inference_ablations}
\paragraph{Inference sparsity.}
\label{app:budget}
Table~\ref{tab:budget} evaluates the Wan2.1-1.3B models of Table~\ref{tab:main_results} at 95\% and 80\% sparsity at inference, without retraining.

\begin{table}[!htbp]
\centering
\caption{Changing the sparsity at inference on Wan2.1-1.3B.}
\label{tab:budget}
\small
\setlength{\tabcolsep}{5.5pt}
\begin{tabular}{lcccc}
\toprule
Method & VBench$\uparrow$ & PSNR$\uparrow$ & SSIM$\uparrow$ & LPIPS$\downarrow$ \\
\midrule
\multicolumn{5}{l}{\textit{95\% sparsity}} \\
\cmidrule(lr){1-5}
SLA & 83.64 & 15.63 & 0.575 & 0.522 \\
VMoBA & 82.86 & 14.35 & 0.518 & 0.594 \\
\rowcolor{nvlight}\textbf{Frame Attention} & \textbf{83.93} & \textbf{16.18} & \textbf{0.597} & \textbf{0.493} \\
\midrule
\multicolumn{5}{l}{\textit{80\% sparsity}} \\
\cmidrule(lr){1-5}
SLA & 83.49 & 15.91 & 0.590 & 0.489 \\
VMoBA & 83.10 & \textbf{16.85} & 0.620 & 0.451 \\
\rowcolor{nvlight}\textbf{Frame Attention} & \textbf{83.59} & 16.79 & \textbf{0.622} & \textbf{0.448} \\
\bottomrule
\end{tabular}
\end{table}

\paragraph{Branch ablation.}
\label{app:branch_ablation}
We evaluate the same trained Wan model on 352 matched VBench samples after disabling either branch at inference, without retraining. Sparse-only retains only the selected exact attention, while full approximation reconstructs all key regions using the existing templates, estimated masses, and learned output mapping. Table~\ref{tab:branch_ablation} includes the full model rerun under the same protocol: tail compensation improves the overall score, while exact computation is particularly important for semantic alignment. These comparisons assess the dependence of the trained model on each branch, rather than the performance of separately trained alternatives.

\begin{table}[!htbp]
\centering
\caption{Inference branch ablation on Wan (VBench, \%).}
\label{tab:branch_ablation}
\small
\setlength{\tabcolsep}{4.5pt}
\begin{tabularx}{\columnwidth}{@{}l*{3}{>{\centering\arraybackslash}X}@{}}
\toprule
Setting & Quality & Semantic & Overall \\
\midrule
\multicolumn{1}{@{}>{\columncolor{nvlight}[0pt][\tabcolsep]}l}{\textbf{Frame Attention}} &
\cellcolor{nvlight}\best{87.23} & \cellcolor{nvlight}\best{75.00} &
\multicolumn{1}{>{\columncolor{nvlight}[\tabcolsep][0pt]}c@{}}{\best{84.79}} \\
Sparse-only & 86.64 & 74.51 & 84.22 \\
Full approximation & 80.64 & 9.67 & 66.45 \\
\bottomrule
\end{tabularx}
\end{table}

\subsection{Template Approximation}
\label{app:frame_map_error}
Table~\ref{tab:oracle_error} is measured on two real videos with their captions at denoising timesteps 100, 500, and 900; Wan and LTX-Video use the same videos and MiniMax-H3 uses two others. For Wan, we record layers 0, 15, and 29, heads 0 and 10, and query frames 0, 10, and 20, with five query positions in each frame at its four corners and center; LTX-Video and MiniMax-H3 use grids of the same form. For these layers and heads, the selected blocks cover 44\%, 53\%, and 48\% of the attention in the three models, less than the 67\% averaged over all layers and heads of Wan (Sec.~\ref{sec:frame_analysis}), so dropping the remaining blocks costs more here than on average. The linear kernel uses the ELU+1 feature map on the current queries and keys without training. Table~\ref{tab:supp_map_error} repeats the comparison with true masses, which isolates the distribution within each block, and adds a template shared by all heads of a layer, a template defined on relative offsets, and an isotropic 2D Gaussian kernel. The per-head template has the lowest error in every setting.

\begin{table*}[!t]
\centering
\caption{Attention-map $L_1$ error on the trained models with estimated and true masses, on the queries of Table~\ref{tab:oracle_error}.}
\label{tab:supp_map_error}
\small
\setlength{\tabcolsep}{6pt}
\begin{tabular}{@{}lcccccc@{}}
\toprule
& \multicolumn{3}{c}{Estimated masses} & \multicolumn{3}{c}{True masses} \\
\cmidrule(lr){2-4}\cmidrule(lr){5-7}
Unselected regions & Wan & LTX & H3 & Wan & LTX & H3 \\
\midrule
Dropped & 1.120 & 0.933 & 1.031 & 1.120 & 0.933 & 1.031 \\
Linear kernel & 0.677 & 0.770 & 0.963 & 0.447 & 0.544 & 0.774 \\
Block mean & 0.607 & 0.730 & 0.927 & 0.458 & 0.560 & 0.788 \\
Gaussian kernel & 0.755 & 0.754 & 0.884 & 0.618 & 0.586 & 0.737 \\
Template shared by heads & 0.609 & 0.698 & 0.896 & 0.454 & 0.521 & 0.745 \\
Relative-offset template & 0.591 & 0.659 & 0.815 & 0.475 & 0.474 & 0.619 \\
\rowcolor{nvlight}Per-head template & \textbf{0.578} & \textbf{0.650} & \textbf{0.804} & \textbf{0.424} & \textbf{0.461} & \textbf{0.580} \\
\bottomrule
\end{tabular}
\end{table*}

\paragraph{Reuse across denoising steps.} Table~\ref{tab:supp_step_reuse} compares a template calibrated at timestep 500 with templates calibrated at each evaluated timestep, on the same layers and heads, with templates fitted on two of the inputs and evaluated on the other two at timesteps 100, 300, 500, and 900. The error is the $L_1$ distance between the normalized unselected attention and its reconstruction. Calibrating at each step lowers it by at most 3.5\%. On Wan, replacing the templates of the trained model with a separate set for each of the 50 denoising steps, which takes 50 times the storage, changes the overall VBench score by only 0.08.

\begin{table}[!htbp]
\centering
\caption{Error on the unselected attention with a template calibrated at timestep 500 and at each evaluated timestep.}
\label{tab:supp_step_reuse}
\small
\setlength{\tabcolsep}{5pt}
\begin{tabular}{@{}lcccc@{}}
\toprule
& \multicolumn{2}{c}{Estimated masses} & \multicolumn{2}{c}{True masses} \\
\cmidrule(lr){2-3}\cmidrule(lr){4-5}
Model & Fixed & Per step & Fixed & Per step \\
\midrule
Wan & 0.891 & 0.885 & 0.666 & 0.658 \\
LTX & 1.057 & 1.049 & 0.796 & 0.791 \\
H3 & 1.302 & 1.283 & 0.966 & 0.932 \\
\bottomrule
\end{tabular}
\end{table}

\subsection{Cross-Resolution Transfer}
\label{app:resolution_transfer}

\begin{figure}[!h]
\centering
\includegraphics[width=\linewidth]{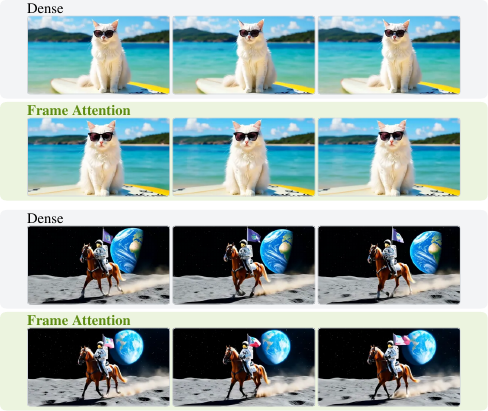}
\caption{Cross-resolution transfer on Wan2.1-1.3B, trained at 480p and run at 720p (1280$\times$704) without further training. Each column shows the same time in the paired videos.}
\label{fig:resolution_transfer}
\end{figure}

Apart from the templates, Frame Attention has no parameters tied to the frame size, so a checkpoint trained at one resolution can be deployed at another by recalibrating the templates alone. We apply this procedure to Wan2.1-1.3B and run the 480p-trained Dense and Frame Attention checkpoints at 720p (1280$\times$704) without further training, recalibrating the templates from dense attention maps on the 720p latent grid. The Frame Attention checkpoint in this experiment keeps seven of the 30 layers dense. As shown in Fig.~\ref{fig:resolution_transfer}, Frame Attention preserves the scene composition and subject appearance of Dense at 720p, indicating that the recalibrated templates remain effective at the new resolution.

\section{Implementation Details}
\label{app:implementation}
We implement the exact branch as a Triton kernel with SLA-style block-sparse scheduling. For each query block, a compact index list identifies the selected key blocks, so the kernel reads keys and values directly from their original buffers without constructing expanded tensors. The kernel processes the selected blocks sequentially and maintains an online softmax (Sec.~\ref{app:online_softmax}) over the entire selected support, producing a jointly normalized output without materializing the attention matrix.

The template branch computes each summary $\bm B_r=\bm S_a\bm V_r$ once per attention call, reuses it across query frames, and then combines the summaries with the hierarchical weights over the unselected regions. For training, the exact branch recomputes attention probabilities from the saved normalization statistics in the backward pass and accumulates gradients directly into the original key and value buffers.

Routing locates the $k$-th largest pooled score with a binary search and compacts the selected blocks with a prefix sum, instead of sorting each row of scores. When the region length is not a multiple of the tile width, the remaining tokens are accumulated as a single matrix product rather than one rank-one update per token. The number of warps and the pipeline depth of each kernel are tuned per shape.

In inference, the product of the attention probabilities with the values in the exact branch and the tail projection each use a single BF16 matrix product, as dense attention kernels do with their own probabilities. In training, both are evaluated in FP32 emulated by two BF16 passes.

\paragraph{Compact templates.} Because the spatial patterns are largely translation invariant, a template can be stored as a distribution over the 2D offset between the key and the query position, with $\mathcal O(M)$ entries per head instead of $M^2$, and expanded to the $M\times M$ form when the model is loaded. The templates of all layers then take 8.4\,MiB for Wan2.1 at 480p, 5.1\,MiB for LTX-Video, and 36.3\,MiB for MiniMax-H3 in FP32, and about half of that in BF16. Replacing the templates of the trained Wan model with this form at inference, without retraining, changes the overall VBench score from 84.94\% to 84.93\%. Training directly with compact templates, rather than converting them afterwards, is left for future work.

\paragraph{Computational cost.}
\label{app:frame_cost}
We list all cost terms of Frame Attention for a single head with $F$ frames, $M$ tokens per frame, and head dimension $d$. Exact attention over $k$ selected blocks of at most $b$ tokens costs $\mathcal O(FMkbd)$, and the template branch costs $\mathcal O(FM^2d)$ to form the value summaries. With $C$ query blocks and $A$ key blocks per frame, routing on pooled queries and keys costs $\mathcal O(F^2CAd)$, and combining the block summaries costs at most $\mathcal O(F^2MAd)$. Relative to the $\mathcal O(F^2M^2d)$ cost of dense attention, these two terms are smaller by factors of $CA/M^2$ and $A/M$, respectively. Storing the summaries explicitly requires $\mathcal O(FAMd)$ memory, in addition to the $\mathcal O(M^2)$ template of each head.

\section{Theoretical Analysis}
\label{app:frame_analysis}

\subsection{Tiled Attention with Online Softmax}
\label{app:online_softmax}
Given $\bm Q,\bm K,\bm V\in\mathbb R^{n\times d}$, softmax attention computes the attention weight matrix and the output
\[
\bm P=\operatorname{softmax}\!\left(\frac{\bm Q\bm K^{\top}}{\sqrt d}\right),
\qquad
\bm O=\bm P\bm V.
\]
A naive implementation materializes the $n\times n$ score and weight matrices. For long sequences, these matrices far exceed the on-chip memory of a streaming multiprocessor and must reside in high-bandwidth memory (HBM). The resulting HBM reads and writes during normalization and the multiplication with $\bm V$ make memory access, rather than arithmetic, the main bottleneck.

FlashAttention~\cite{dao2022flashattention, dao2023flashattention2} avoids this traffic by loading tiles of keys and values into on-chip memory and computing attention tile by tile. For a query $\bm q$ and disjoint key regions $\mathcal R_r$, the dense output can be written as
\[
\bm o=\sum_r\exp(\ell_r-\ell)\,\bm o_r,
\qquad
\ell=\log\sum_r\exp(\ell_r),
\]
where $\ell_r$ and $\bm o_r$ are the LSE and locally normalized output of region $\mathcal R_r$. Equation~\eqref{eq:online_merge} evaluates this sum incrementally, one region at a time, so only the running LSE and output need to be stored; in practice, the exponentials are computed relative to a running maximum for numerical stability. Block-sparse kernels follow the same procedure but iterate only over the selected regions.

\subsection{Dropping and Reconstructing Unselected Attention}
\label{app:frame_drop_error}
We analyze attention for a fixed query, keys, values, and selected support $\Omega$. The key tokens are partitioned into disjoint regions $\mathcal R_r$, with dense attention
\[
\bm p\big|_{\mathcal R_r}=\pi_r\bm\rho_r,
\qquad
\sum_r\pi_r=1,
\qquad
\sum_{j\in\mathcal R_r}\rho_{r,j}=1.
\]
Here, $\pi_r$ is the attention mass of region $r$, and $\bm\rho_r$ is its conditional distribution. Let
$\alpha=\sum_{r\in\Omega}\pi_r$, with $0<\alpha<1$.

Let $\mathcal U=\bigcup_{r\in\Omega}\mathcal R_r$ be the selected token support. Hard sparse attention discards the remaining tokens and renormalizes:
\[
\widehat p_{\mathrm{drop},j}
=
\begin{cases}
p_j/\alpha, & j\in\mathcal U,\\
0, & j\notin\mathcal U.
\end{cases}
\]
Its attention-map error is
\begin{align}
\|\bm p-\widehat{\bm p}_{\mathrm{drop}}\|_1
&=\sum_{j\in\mathcal U}
  \left|\frac{p_j}{\alpha}-p_j\right|
  +\sum_{j\notin\mathcal U}p_j \nonumber\\
&=\left(\frac{1}{\alpha}-1\right)\alpha
  +(1-\alpha) \nonumber\\
&=2(1-\alpha).
\label{eq:app_frame_drop_error}
\end{align}
The selected support gains mass $1-\alpha$ through renormalization, while the unselected support loses the same amount.

Next, consider a reconstruction that retains the true region masses and replaces only the unselected conditional distributions with normalized templates $\bm S_r$:
\[
\widehat{\bm p}_{\mathrm{pattern}}\big|_{\mathcal R_r}
=
\begin{cases}
\pi_r\bm\rho_r, & r\in\Omega,\\
\pi_r\bm S_r, & r\notin\Omega.
\end{cases}
\]
Writing $d_r=\|\bm\rho_r-\bm S_r\|_1$, disjointness of the regions gives
\begin{align}
\|\bm p-\widehat{\bm p}_{\mathrm{pattern}}\|_1
&=\sum_{r\notin\Omega}\pi_r d_r \nonumber\\
&\leq 2\sum_{r\notin\Omega}\pi_r
=2(1-\alpha),
\label{eq:app_frame_pattern_error}
\end{align}
since the $L_1$ distance between two probability distributions is at most $2$. The improvement over hard dropping is therefore
\begin{equation}
E_{\mathrm{drop}}-E_{\mathrm{pattern}}
=\sum_{r\notin\Omega}\pi_r(2-d_r).
\label{eq:app_frame_pattern_gain}
\end{equation}
This comparison isolates the benefit of reconstructing spatial structure under accurate region masses.

\subsection{Optimal Shared Spatial Pattern}
\label{app:frame_pattern_optimality}

For a fixed query at spatial position $x$, take whole key frames as regions and write
\[
p(f,u)=\pi_f\rho_f(u),
\qquad
m(u)=\sum_f\pi_f\rho_f(u),
\]
where $f$ indexes key frames and $u$ indexes spatial positions. The distribution $\bm m$ is the spatial marginal of the joint attention distribution. In this subsection, $\bm S$ denotes the template row $\bm S[x,\cdot]$, with entries $S(u)$.

For a normalized shared template $\bm S$ that is positive wherever $\bm m$ is positive, consider the mass-weighted conditional KL objective
\[
\mathcal L(\bm S)
=\sum_f\pi_f D_{\mathrm{KL}}(\bm\rho_f\|\bm S).
\]
Adding and subtracting $\log m(u)$ yields
\begin{align}
\mathcal L(\bm S)
&=\sum_{f,u}p(f,u)
  \log\frac{\rho_f(u)}{S(u)} \nonumber\\
&=\sum_{f,u}p(f,u)
  \log\frac{\rho_f(u)}{m(u)}
  +\sum_{f,u}p(f,u)
  \log\frac{m(u)}{S(u)} \nonumber\\
&=I(\mathsf F;\mathsf U)+D_{\mathrm{KL}}(\bm m\|\bm S).
\label{eq:frame_marginal_optimality}
\end{align}
Here, $\mathsf F$ denotes key-frame identity and $\mathsf U$ denotes spatial position. The mutual information $I(\mathsf F;\mathsf U)$ is independent of $\bm S$, while the second term is nonnegative and vanishes at $\bm S=\bm m$. Hence,
\begin{equation}
\bm S^\star=\bm m,
\qquad
\min_{\bm S}\mathcal L(\bm S)=I(\mathsf F;\mathsf U).
\label{eq:app_frame_optimal_pattern}
\end{equation}
The spatial marginal is therefore the optimal shared template under this objective. The residual mutual information measures frame-dependent spatial structure that a single shared template cannot represent.

For calibration across multiple contexts $c$, let
\[
\overline m(u)=\mathbb E_c[m_c(u)],
\]
where the expectation follows the weighting used in calibration. Applying Eq.~\eqref{eq:frame_marginal_optimality} in each context gives
\[
\mathbb E_c[\mathcal L_c(\bm S)]
=\mathbb E_c[I_c(\mathsf F;\mathsf U)]
+\mathbb E_c[D_{\mathrm{KL}}(\bm m_c\|\bm S)].
\]
The second term further decomposes as
\begin{align}
\mathbb E_c[D_{\mathrm{KL}}(\bm m_c\|\bm S)]
&=\mathbb E_c[D_{\mathrm{KL}}(\bm m_c\|\overline{\bm m})]
  +D_{\mathrm{KL}}(\overline{\bm m}\|\bm S).
\end{align}
Thus,
\begin{align}
\mathbb E_c[\mathcal L_c(\bm S)]
&=\mathbb E_c[I_c(\mathsf F;\mathsf U)]
  +\mathbb E_c[D_{\mathrm{KL}}(\bm m_c\|\overline{\bm m})]
  \nonumber\\
&\quad+D_{\mathrm{KL}}(\overline{\bm m}\|\bm S),
\label{eq:app_frame_calibration_objective}
\end{align}
which is minimized by $\bm S^\star=\overline{\bm m}$.

Applying this result separately at each query spatial position $x$ gives the corresponding template row $\bm S[x,\cdot]$. The result characterizes the KL-optimal shared pattern; it does not imply that a calibrated template equals every input's spatial marginal or minimizes its $L_1$ error.

\subsection{Effect of Estimated Region Weights}
\label{app:frame_mass_error}

The implementation uses estimated region weights. Let $\widehat\pi_r\geq0$ satisfy $\sum_r\widehat\pi_r=1$, and define
\[
\bm H_r=
\begin{cases}
\bm\rho_r, & r\in\Omega,\\
\bm S_r, & r\notin\Omega.
\end{cases}
\]
The resulting reconstruction is
$\widehat{\bm p}|_{\mathcal R_r}=\widehat\pi_r\bm H_r$.
Within each region,
\[
\pi_r\bm\rho_r-\widehat\pi_r\bm H_r
=\pi_r(\bm\rho_r-\bm H_r)
+(\pi_r-\widehat\pi_r)\bm H_r.
\]
Since $\bm H_r$ is normalized, the triangle inequality gives
\begin{align}
\|\bm p-\widehat{\bm p}\|_1
&\leq
\sum_r\pi_r\|\bm\rho_r-\bm H_r\|_1
+\sum_r|\pi_r-\widehat\pi_r| \nonumber\\
&=
\sum_{r\notin\Omega}\pi_r d_r
+\underbrace{\|\bm\pi-\widehat{\bm\pi}\|_1}_{\varepsilon_{\mathrm{mass}}}.
\label{eq:frame_map_error}
\end{align}
The bound separates spatial-pattern mismatch from region-mass estimation error. Comparing it with Eq.~\eqref{eq:app_frame_drop_error}, a sufficient condition for a smaller attention-map error than hard dropping is
\begin{equation}
\varepsilon_{\mathrm{mass}}
<
\sum_{r\notin\Omega}\pi_r(2-d_r).
\label{eq:frame_improvement_condition}
\end{equation}

For the convex gated formulation in Eq.~\eqref{eq:frame_gate}, with the gate $\gamma\in[0,1]$ of the query at hand, the selected branch is the exact conditional attention on $\mathcal U$, while the tail uses normalized estimated weights $\widehat\mu_r$. Its effective region masses are
\[
\widehat\pi_r=
\begin{cases}
\gamma\pi_r/\alpha, & r\in\Omega,\\
(1-\gamma)\widehat\mu_r, & r\notin\Omega,
\end{cases}
\qquad 0\leq\gamma\leq1.
\]
Let $\mu_r=\pi_r/(1-\alpha)$ be the true normalized tail masses. The selected regions contribute $|\alpha-\gamma|$ to the mass error, so
\begin{align}
\varepsilon_{\mathrm{mass}}
&=|\alpha-\gamma|
+\|(1-\alpha)\bm\mu-(1-\gamma)\widehat{\bm\mu}\|_1
\nonumber\\
&=|\alpha-\gamma|
+\|(\gamma-\alpha)\bm\mu
  +(1-\gamma)(\bm\mu-\widehat{\bm\mu})\|_1
\nonumber\\
&\leq2|\alpha-\gamma|
+(1-\gamma)\|\bm\mu-\widehat{\bm\mu}\|_1.
\label{eq:frame_gate_mass_error}
\end{align}
Combining the bounds yields
\begin{equation}
\|\bm p-\widehat{\bm p}\|_1
\leq
2|\alpha-\gamma|
+(1-\gamma)\|\bm\mu-\widehat{\bm\mu}\|_1
+\sum_{r\notin\Omega}\pi_r d_r.
\label{eq:app_frame_complete_error}
\end{equation}
The three terms correspond to gate mismatch, relative tail-weight estimation, and spatial-pattern approximation.

Finally, for fixed value vectors $\bm v_j$, let
$V_{\max}=\max_j\|\bm v_j\|_2$. The output error satisfies
\begin{align}
\|\bm o-\widehat{\bm o}\|_2
&=\left\|\sum_j(p_j-\widehat p_j)\bm v_j\right\|_2
\nonumber\\
&\leq\sum_j|p_j-\widehat p_j|\,\|\bm v_j\|_2
\nonumber\\
&\leq V_{\max}\|\bm p-\widehat{\bm p}\|_1.
\label{eq:frame_output_error}
\end{align}
A smaller attention-map error tightens this bound, although it does not necessarily imply a smaller realized output error or better generation quality.

\section{Extended Related Work}
\label{app:related_work}

\subsection{Video Diffusion Transformers}

Video diffusion transformers model a video as a sequence of latent spatiotemporal tokens. Latte~\cite{ma2024latte} explores spatial and temporal transformer blocks for latent video diffusion, CogVideoX~\cite{yang2025cogvideox} develops an expert transformer for text-to-video generation, and HunyuanVideo~\cite{kong2024hunyuanvideo} and Wan~\cite{wan2025wan} scale such models to more than ten billion parameters. Unlike factorized spatial and temporal attention, full 3D attention lets every token attend to all spatiotemporal positions, but its cost grows quadratically with the number of tokens. This cost is a major obstacle to generating longer videos at higher resolutions.

\subsection{Efficient Attention for Video Generation}

Sparse attention reduces computation by restricting attention to selected tokens or blocks. Sliding Tile Attention~\cite{zhang2025fast} exploits locality with tile-aligned sliding windows that map efficiently to GPUs. SparseVideoGen~\cite{xi2025sparse} classifies attention heads as spatial or temporal through online profiling and applies the corresponding sparse patterns. VSA~\cite{zhang2026faster} makes sparse attention trainable for video diffusion, and VMoBA~\cite{wu2026vmoba} adapts block partitioning and selection to the spatiotemporal layout of video tokens.

Most of these methods concentrate computation on the selected regions and drop the contributions of the others. Hybrid approaches instead add a low-cost branch to compensate for the dropped regions. Related work on efficient sequence modeling explores linear recurrence~\cite{du2026mom,hu2026improving} and hybrid architectures that combine recurrence with softmax attention~\cite{du2026native,lan2025liger,team2026kimi}. In video diffusion, SLA~\cite{zhang2026sla} observes that attention weights split into a small fraction of large weights with high rank and the remaining weights with very low rank, and therefore computes the former with sparse softmax attention and the latter with a trainable linear-attention branch. SALAD~\cite{fang2026salad} also combines sparse and linear branches with multi-level scaling, while RoPeSLR~\cite{liu2026ropeslr} uses position-aware low-rank background compensation. Other methods approximate the unselected blocks with block-wise Taylor expansions~\cite{li2026pisa}, key--value centroids~\cite{zhou2026svgear}, or pooled keys and values~\cite{xing2026sinksparse}, and SLA2~\cite{zhang2026sla2} learns the routing between the sparse and linear branches. Sol-Attn~\cite{li2026solattn} uses pooled-key proxy scores to approximate unselected contributions to both the softmax numerator and denominator within online softmax. Re-ttention~\cite{chen2025rettention} corrects sparse normalization and restores residual outputs cached at earlier denoising steps. Frame Attention also approximates the unselected regions, but with estimated frame-level attention masses and normalized intra-frame distributions calibrated offline, which preserve the spatial structure of the dropped attention.

\subsection{Structure-Aware Spatiotemporal Attention}

Efficient attention can also exploit the spatial and temporal organization of video tokens. Efficient-vDiT~\cite{ding2025efficient} builds sparse masks from attention patterns that repeat across frame blocks, while Radial Attention~\cite{li2026radial} and Compact Attention~\cite{li2025compact} determine attention windows from spatial locality and temporal distance. DraftAttention~\cite{shen2025draftattention} guides sparse region selection with pooled query and key representations. Other work replaces dense attention with structured operators, such as the matrix attention of FrameDiT~\cite{le2026framedit} and Monarch-structured attention~\cite{liang2026vmonarch,agarwal2026monarchrt}. Recent studies further find that the high-mass attention structure of each head repeats across frames and prompts and can be identified offline from calibration data~\cite{yehezkel2026calibatt,zhou2026scalingattention,jia2026stripe,xing2026sinksparse}.

These methods mainly use such structure to decide where attention should be computed. Frame Attention instead uses it to approximate the attention that is not computed. It calibrates normalized intra-frame attention distributions rather than sparse masks, and reuses them together with estimated frame-level masses to reconstruct the regions left out by sparse selection.